\pdfoutput=1
\documentclass[conference]{IEEEtran}

\usepackage{cite}
\usepackage{amsmath,amssymb,amsfonts}
\usepackage{algorithmic}
\usepackage{graphicx}
\usepackage{textcomp}
\usepackage{xcolor}
\usepackage[hyphens]{url}
\usepackage[hidelinks]{hyperref}
\makeatletter
\newcommand{\hyphenurl}[1]{{\def\UrlBreaks{\do\-}\def\UrlBigBreaks{}%
  \def\UrlOrds{\do\*\do\~\do\'\do\"\do\.\do\/\do\:\do\@\do\_\do\?\do\&\do\=\do\#\do\,\do\;\do\!\do\|\do\>\do\]\do\)\do+}%
  \url{#1}}}
\makeatother

\begin{document}

\title{When Maps Are Incomplete: Evaluating Vision-Language-Guided Navigation Against Nav2\\
}

\author{\IEEEauthorblockN{Brian Fitzpatrick}
\IEEEauthorblockA{\textit{dept. of Mechanical Engineering} \\
\textit{Mississippi State University}\\
Starkville, MS \\
bnf159@msstate.edu }
\and
\IEEEauthorblockN{Noorbakhsh Amiri Golilarz}
\IEEEauthorblockA{\textit{dept. of Computer Science} \\
\textit{The University of Alabama}\\
Tuscaloosa, AL \\
namirigolilarz@ua.edu}
\and
\IEEEauthorblockN{Soroush Korivand}
\IEEEauthorblockA{\textit{dept. of Mechanical Engineering} \\
\textit{Mississippi State University}\\
Starkville, MS \\
skorivand@me.msstate.edu}
}

\maketitle

\begin{abstract}
Real-world mobile robots may not always have access to complete or accurate prior maps. In such cases, vision-language models (VLMs), which combine visual perception with semantic reasoning, offer a promising way to interpret environmental changes and revise navigation decisions. This study develops and evaluates two VLM-guided navigation architectures under incomplete-map conditions. The first uses a double-VLM structure for global route reasoning and local subgoal-region selection. The second uses a single-global VLM planner that generates rolling waypoint plans for Nav2 execution. Both preserve Nav2 for localization, costmap updates, and low-level execution. Three Isaac Sim environments were used: an office with hidden furniture, a maze with an omitted wall, and a warehouse with blocked aisles. For each environment, a true map generated an oracle path, while trials used an incomplete test map. Results show that Nav2 performed best when hidden obstacles were detected early, achieving 100\% success in the office, but struggled after committing to blocked routes. The single-global VLM planner achieved 100\% success in the maze, while the double-VLM planner showed blocked-route recognition but suffered from local execution failures. These findings suggest that VLMs are most useful for high-level route reinterpretation, while geometric planners remain essential for local execution.
\end{abstract}


\section{Introduction}

Mobile robot navigation is commonly formulated as goal-directed planning over a prior map of the environment. In many indoor applications, this map is generated before deployment using simultaneous localization and mapping (SLAM) or another mapping procedure, and the robot later relies on it for localization, global planning, and local obstacle avoidance. However, the execution environment may differ from the mapped environment. Objects can be moved, temporary obstacles can block previously open passages, doors or access points can change state, and the original map may miss portions of the workspace due to occlusion, limited sensing, localization drift, or incomplete exploration. Under these conditions, the prior map can become not only incomplete but also misleading, indicating that a route is traversable even when the corresponding physical passage is blocked.

This issue is especially important in structured indoor environments such as offices, warehouses, laboratories, hospitals, and manufacturing facilities, where robots operate in spaces that are partially controlled, shared with humans, and subject to change. In such settings, navigation failures can disrupt human activity, reduce trust, create unsafe interactions, or prevent completion of collaborative tasks \cite{HRI-Nav}. A navigation system must therefore detect inconsistencies between mapped and sensed environments, recover from invalid route commitments, and select alternative routes when the route suggested by the prior map is no longer physically feasible.

Conventional navigation frameworks address map--environment mismatch primarily through geometric sensing and replanning. In ROS~2, Nav2 \cite{nav2docs} provides a mature navigation stack that integrates localization, global planning, local control, behavior-tree orchestration, recovery behaviors, and layered costmaps \cite{MacenkiSurvey}. Such systems are effective when new obstacles can be handled through local avoidance, costmap updates, or global replanning, and recent extensions have improved cost-aware and kinematically feasible planning for different robot morphologies \cite{MacenskiCostaware}. Nevertheless, geometric systems can still struggle in cluttered layouts, narrow passages, and constrained spaces that require route-level recovery \cite{ICRA2023Lense}. In particular, costmap updates do not explicitly explain why a route has become invalid or whether the robot should abandon an entire route family rather than repeatedly attempting minor variations near the same blocked passage.
Semantic and open-vocabulary mapping methods have been introduced to enrich geometric navigation with higher-level scene understanding. Visual-language maps, multimodal language maps, hierarchical scene graphs, and continuously updated semantic representations can support language-grounded navigation, landmark disambiguation, spatial abstraction, and high-level planning \cite{VLmaps4Nav}. Related VLM-based navigation and embodied AI systems further show that pretrained multimodal models can reason over visual observations, task context, and action possibilities \cite{LM-Nav,ShahSemanticGuess,RT-2,NaVid}. However, much of this work focuses on open-vocabulary goal localization, language-conditioned exploration, instruction following, or mapless navigation. Less is known about how VLM-guided route reasoning should be integrated with a standard map-based stack such as Nav2, or how such hybrid systems behave when a fixed-goal navigation task is affected by an incomplete or misleading prior occupancy map.

This paper evaluates VLM-guided hybrid navigation under controlled incomplete-map conditions. The goal is not to replace geometric navigation or claim that VLM-guided methods universally outperform Nav2, but to determine when VLM-based route reinterpretation provides practical benefit, when conventional geometric replanning is sufficient, and what failure modes arise when semantic guidance is layered on top of a standard navigation stack. Two architectures are developed and compared against a conventional Nav2 baseline: a double-VLM architecture that separates global route reasoning from local subgoal-region selection, and a Single-Global VLM architecture that generates rolling waypoint plans for Nav2 execution. In both cases, Nav2 remains responsible for localization, costmap updates, path planning, and low-level motion execution. The methods are evaluated in three Isaac Sim environments with paired true and incomplete test maps: an office with hidden furniture obstacles, a maze with an omitted wall, and a shelved warehouse with blocked aisles. The contributions of this paper are as follows:
\begin{itemize}
    \item A controlled incomplete-map navigation evaluation is formulated using paired true and test occupancy maps across three simulated indoor environments.

    \item Two VLM-guided hybrid navigation architectures are developed and compared with a conventional Nav2 baseline under matched sensing, localization, and execution conditions.

    \item The evaluation identifies when VLM-based route reinterpretation improves navigation and when performance remains limited by waypoint grounding, local execution, and route-commitment stability.
\end{itemize}

\begin{figure}[t]
    \centering
    \includegraphics[width=0.5\linewidth]{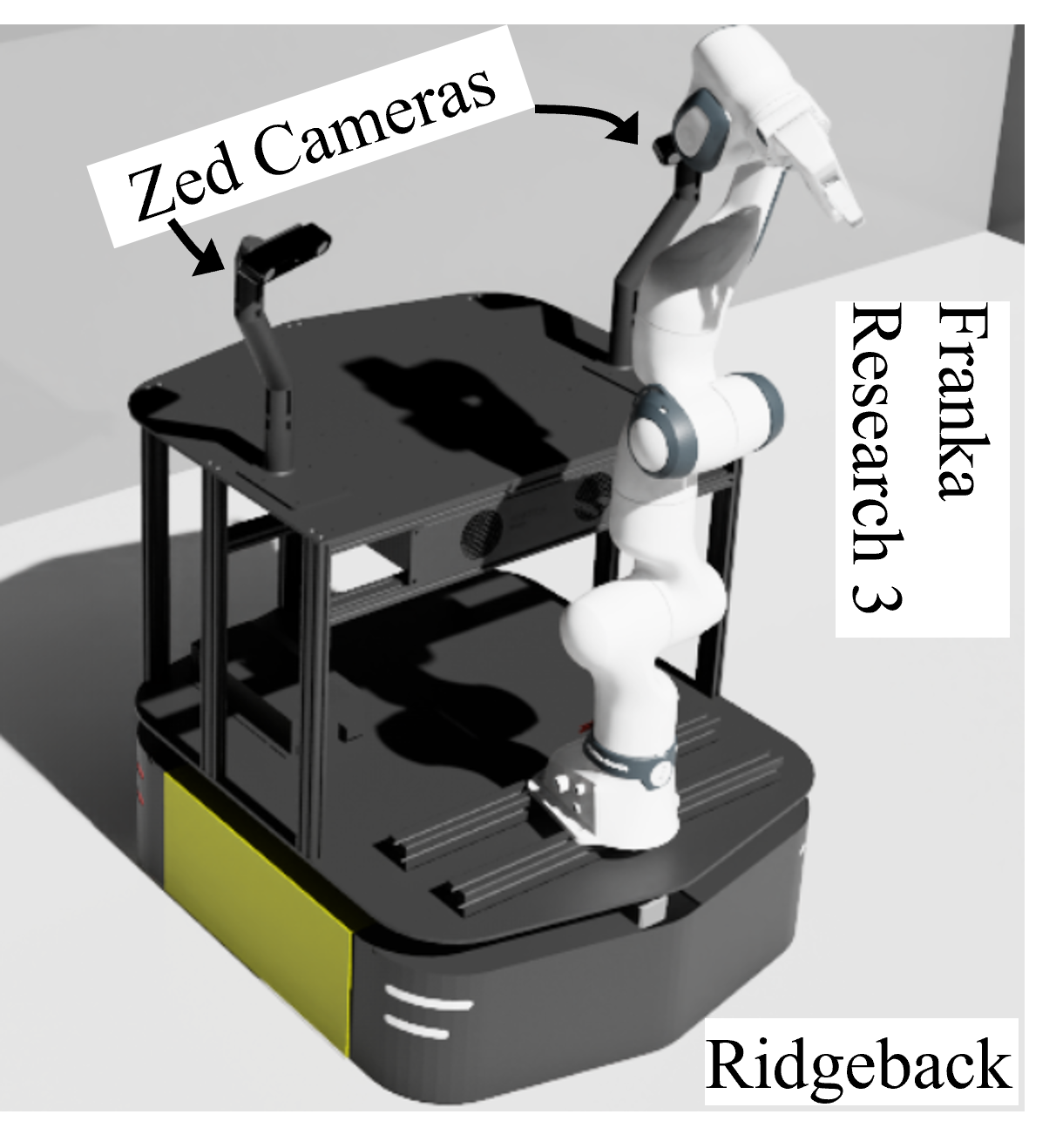}
    \caption{Simulated robot platform consisting of a Ridgeback R100 mobile base, a Franka Research 3 manipulator, and dual ZED cameras mounted on a custom fixture.}
    \label{fig:robot_platform}
    \vspace{-0.65cm}
\end{figure}

\begin{figure*}[t]
    \centering
    \vspace{-0.25cm}
    \includegraphics[width=0.7\textwidth]{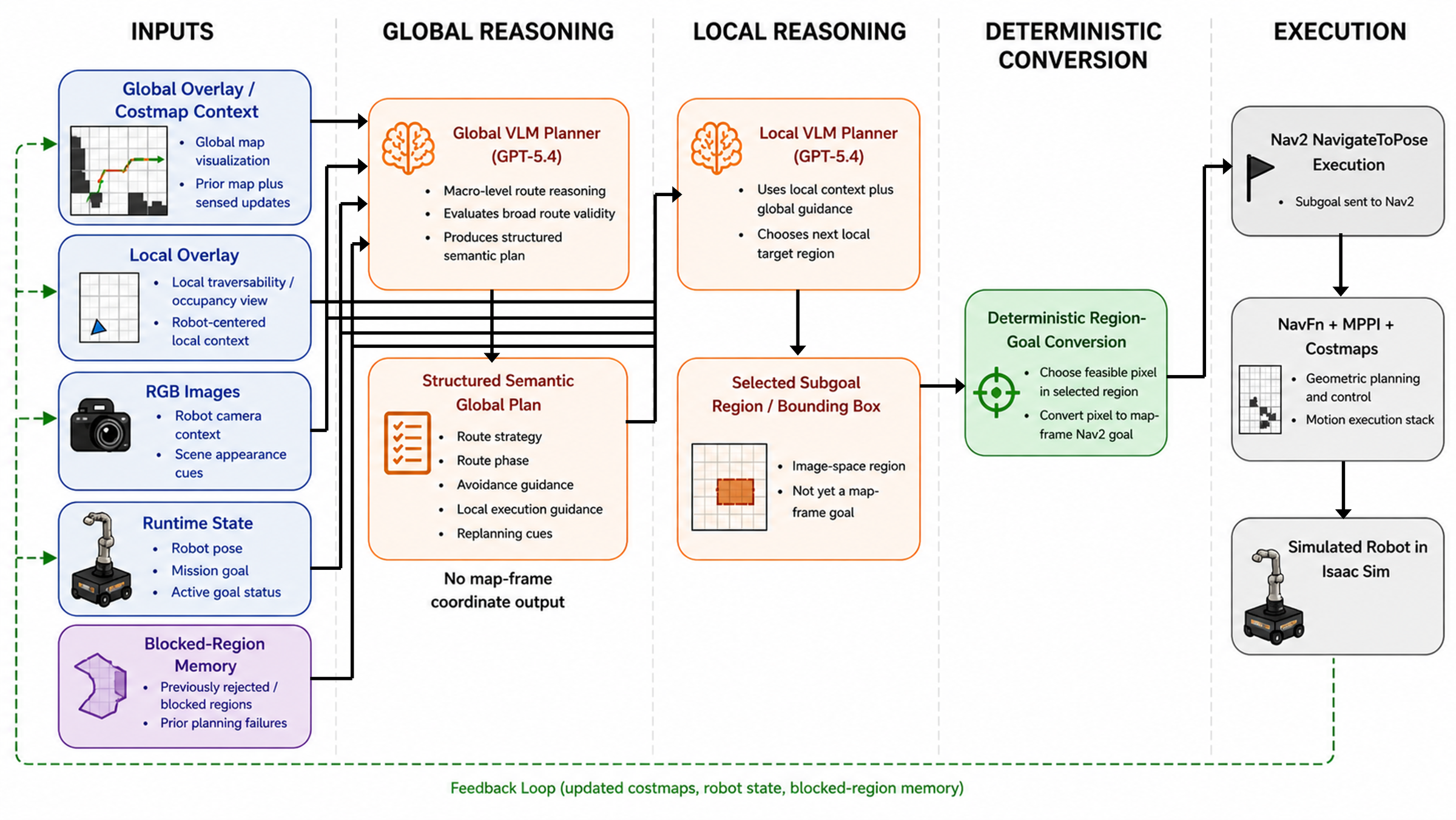}
    \caption{Double-VLM planning architecture using overlays, RGB imagery, runtime state, and blocked-region memory for hierarchical route reasoning. The global VLM provides semantic guidance, while the local VLM selects an image-space subgoal region that is converted into a feasible map-frame Nav2 goal.}
    \vspace{-0.25cm}
    \label{fig:double_vlm_architecture}
\end{figure*}

\section{Materials and Methods}

\subsection{Simulation Platform and Shared Navigation Stack}

The evaluation was conducted in Isaac Sim using the mobile-manipulation platform shown in Fig.~\ref{fig:robot_platform}. The platform consisted of a Clearpath Ridgeback R100 mobile base with a front-mounted Franka Research 3 manipulator and dual ZED cameras. Although the Ridgeback is omnidirectional, all trials used a differential-drive motion model for consistency across methods. Robot motion was simulated through a planar D6 joint, with ROS~2 velocity commands mapped to the simulated base.

All methods used the same ROS~2/Nav2 execution stack. Adaptive Monte Carlo Localization (AMCL) provided localization, NavFn generated global paths, Model Predictive Path Integral (MPPI) control provided local control, and LiDAR-informed local and global costmaps incorporated runtime obstacle observations from a simulated front-facing 2D LiDAR. This shared sensing, localization, costmap, and execution configuration ensured that performance differences were due to the navigation strategy rather than low-level control or simulation differences.\footnote{All code, maps, and experimental assets are publicly available at \hyphenurl{https://github.com/bfitz-research/incomplete-map-navigation-lvlm}.}

\subsection{Navigation Architectures}

\begin{figure*}[t]
    \centering
    \vspace{-0.25cm}
    \includegraphics[width=0.7\textwidth]{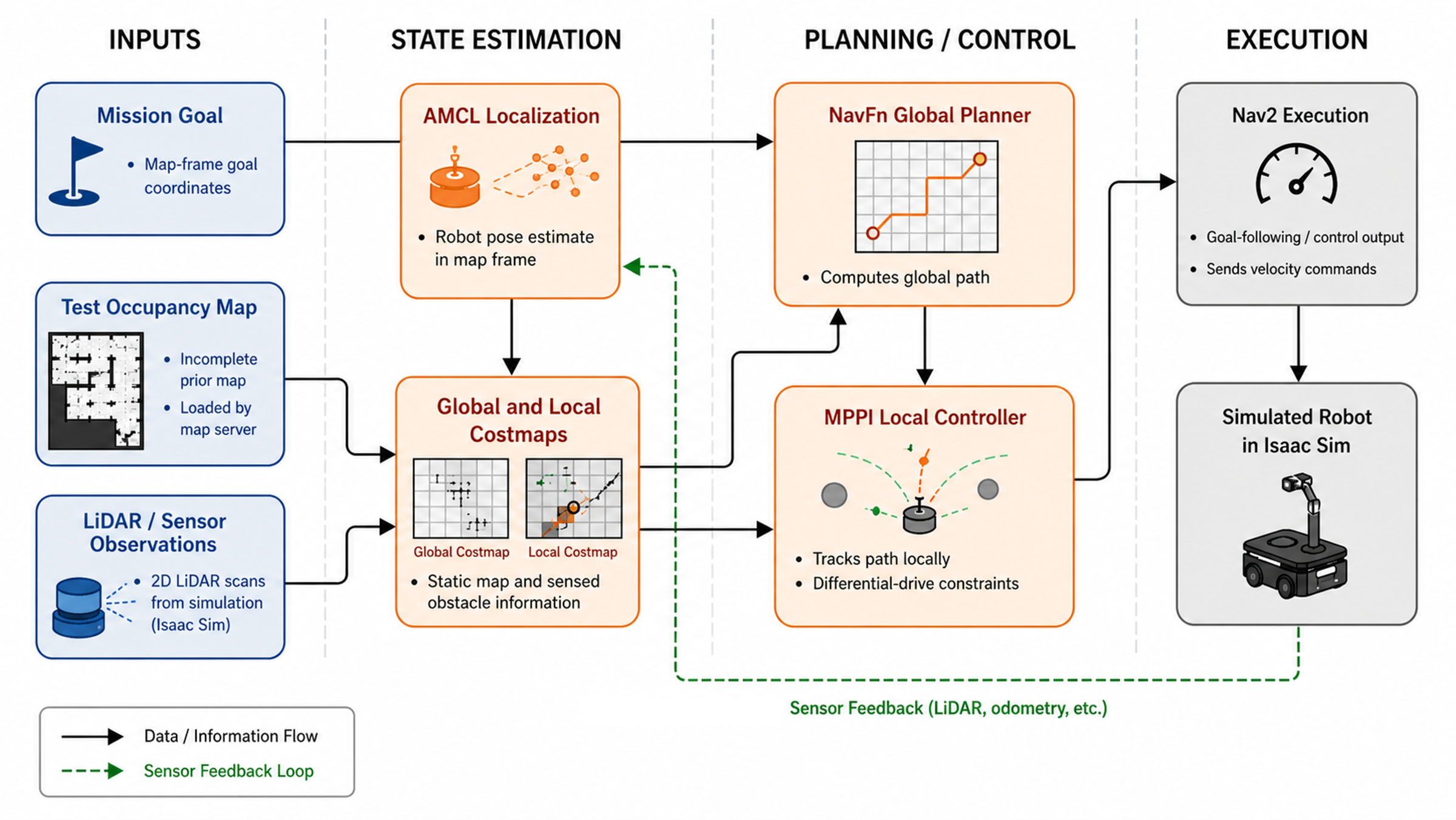}
    \caption{Nav2 baseline navigation architecture. The system uses the incomplete test map, AMCL localization, and LiDAR-informed costmaps. NavFn generates a global path, while MPPI produces local control commands for execution in Isaac Sim.}
    \label{fig:nav2_baseline}
    \vspace{-0.25cm}
\end{figure*}

Three methods were evaluated: a conventional Nav2 baseline, a double-VLM planner, and a Single-Global VLM planner. The Nav2 baseline, shown in Fig.~\ref{fig:nav2_baseline}, used the incomplete test map, LiDAR-updated costmaps, and a single map-frame \texttt{NavigateToPose} goal. It handled map--environment mismatch only through costmap updates, geometric replanning, and local obstacle avoidance, without RGB imagery, VLM reasoning, or semantic route-level inference.

The double-VLM planner, illustrated in Fig.~\ref{fig:double_vlm_architecture}, used two GPT-5.4-based modules through the OpenAI API. The global VLM performed route-level reasoning from the mission goal, robot state, prior plan, RGB context, blocked-region memory, and rendered navigation overlays. It produced structured guidance indicating whether the current route should be maintained, revised, or avoided. The local VLM then converted this guidance into a short-horizon decision by either monitoring the current subgoal, selecting a new rectangular image-space region, or requesting global replanning. Selected regions were grounded deterministically: candidate pixels were checked against the current costmap, unsafe cells were rejected, and a feasible pixel was converted into a map-frame \texttt{NavigateToPose} goal for Nav2 execution.

Blocked-region memory was used by the VLM-guided methods to discourage repeated attempts through route segments that appeared traversable in the incomplete map but proved blocked or unproductive during execution. These regions were stored temporarily and rendered into later overlays as route-level evidence; they did not permanently modify the occupancy map. In the double-VLM planner, this closed-loop guidance was updated approximately every 5~s while Nav2 retained responsibility for executable motion.

\begin{figure*}[t]
    \centering
    \includegraphics[width=0.7\textwidth]{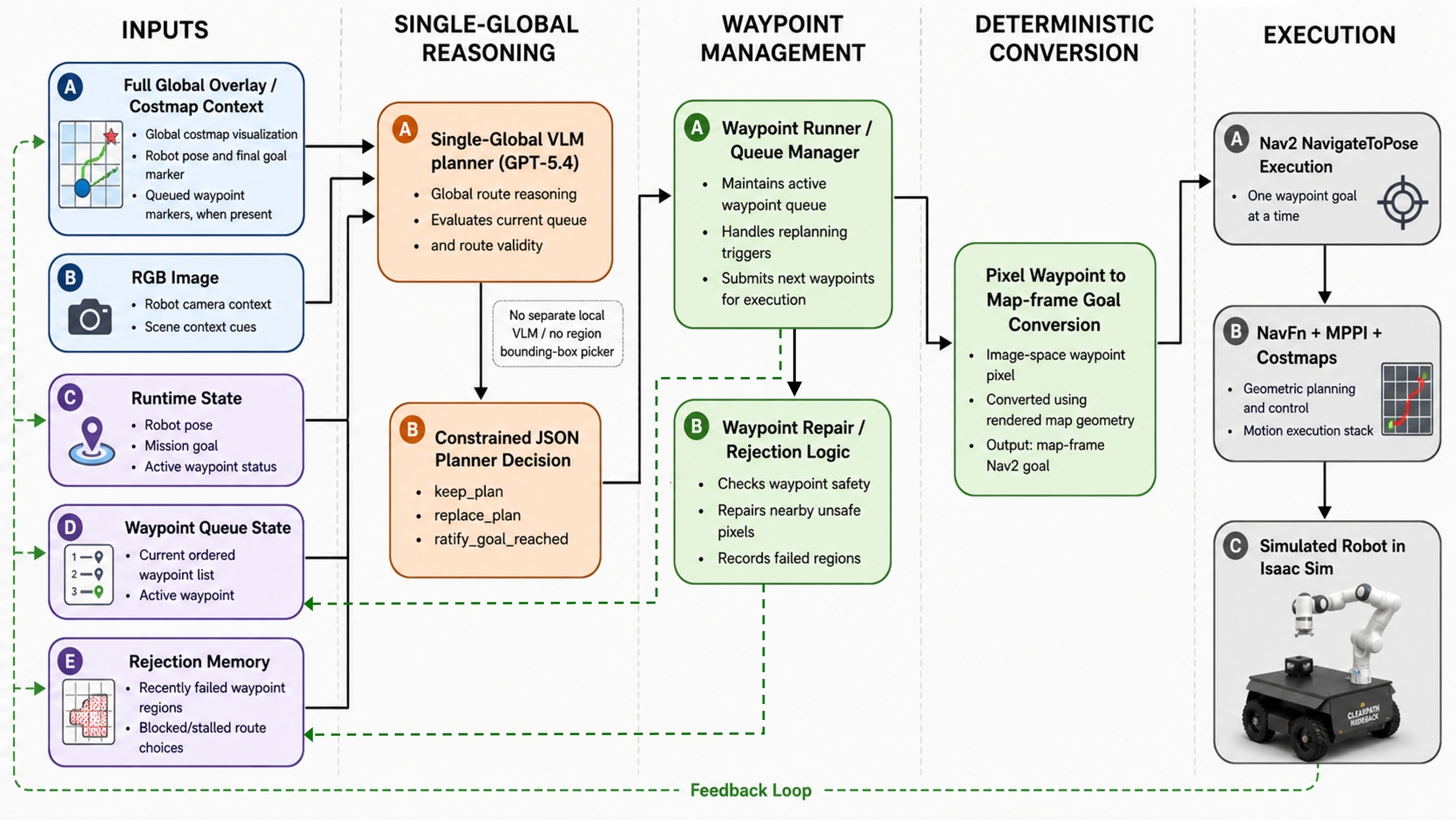}
    \caption{Single-Global VLM planning architecture. The VLM evaluates the global overlay, RGB image, runtime state, waypoint queue, and rejection memory, then returns a constrained JSON decision for waypoint execution through Nav2.}
    \label{fig:single_global_vlm_architecture}
    \vspace{-0.5cm}
\end{figure*}

The Single-Global VLM planner, shown in Fig.~\ref{fig:single_global_vlm_architecture}, used one GPT-5.4-based module as a high-level waypoint planner. Instead of separating global reasoning and local region selection, the VLM evaluated the full global overlay, RGB scene context, runtime state, waypoint queue, and rejection memory, then returned one of three constrained JSON actions: \texttt{keep\_plan}, \texttt{replace\_plan}, or \texttt{ratify\_goal\_reached}. When replanning was required, it generated a short ordered sequence of image-space waypoint pixels on the global overlay. A deterministic waypoint runner converted these pixels into map-frame coordinates, checked waypoint feasibility, and submitted them sequentially to Nav2 as \texttt{NavigateToPose} goals. Replanning occurred periodically and was also triggered by an empty queue, stalled progress, failed waypoint execution, or approach to the end of the active waypoint queue.

\subsection{Environments, Procedure, and Metrics}

Three Isaac Sim environments were used: an office, a simple maze, and a shelved warehouse. For each environment, a complete \textit{true map} and an incomplete \textit{test map} were generated from the same scene. The true map contained all relevant obstacles and was used only for oracle path generation and post hoc interpretation. All runtime trials used the incomplete test map, in which selected obstacles were omitted to create misleading route information.

\begin{figure}[t]
    \centering
    \vspace{-0.25cm}
    \includegraphics[width=0.7\linewidth]{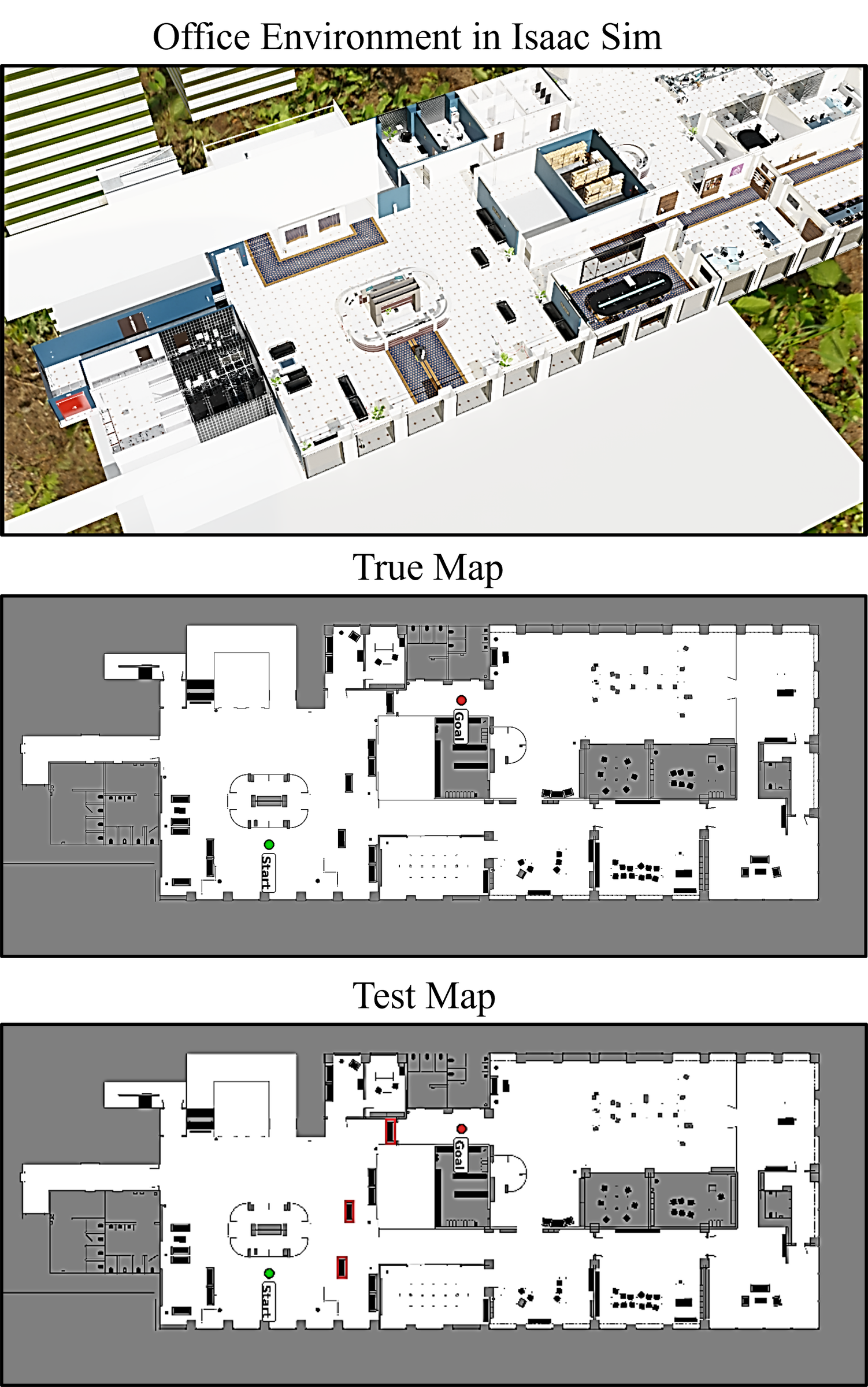}
    \caption{Office environment and occupancy maps, showing the Isaac Sim scene, complete true map, and incomplete test map with selected obstacles omitted.}
    \label{fig:office_environment_maps}
    \vspace{-0.25cm}
\end{figure}

\begin{figure}[t]
    \centering
    \vspace{-0.25cm}
    \includegraphics[width=0.7\linewidth]{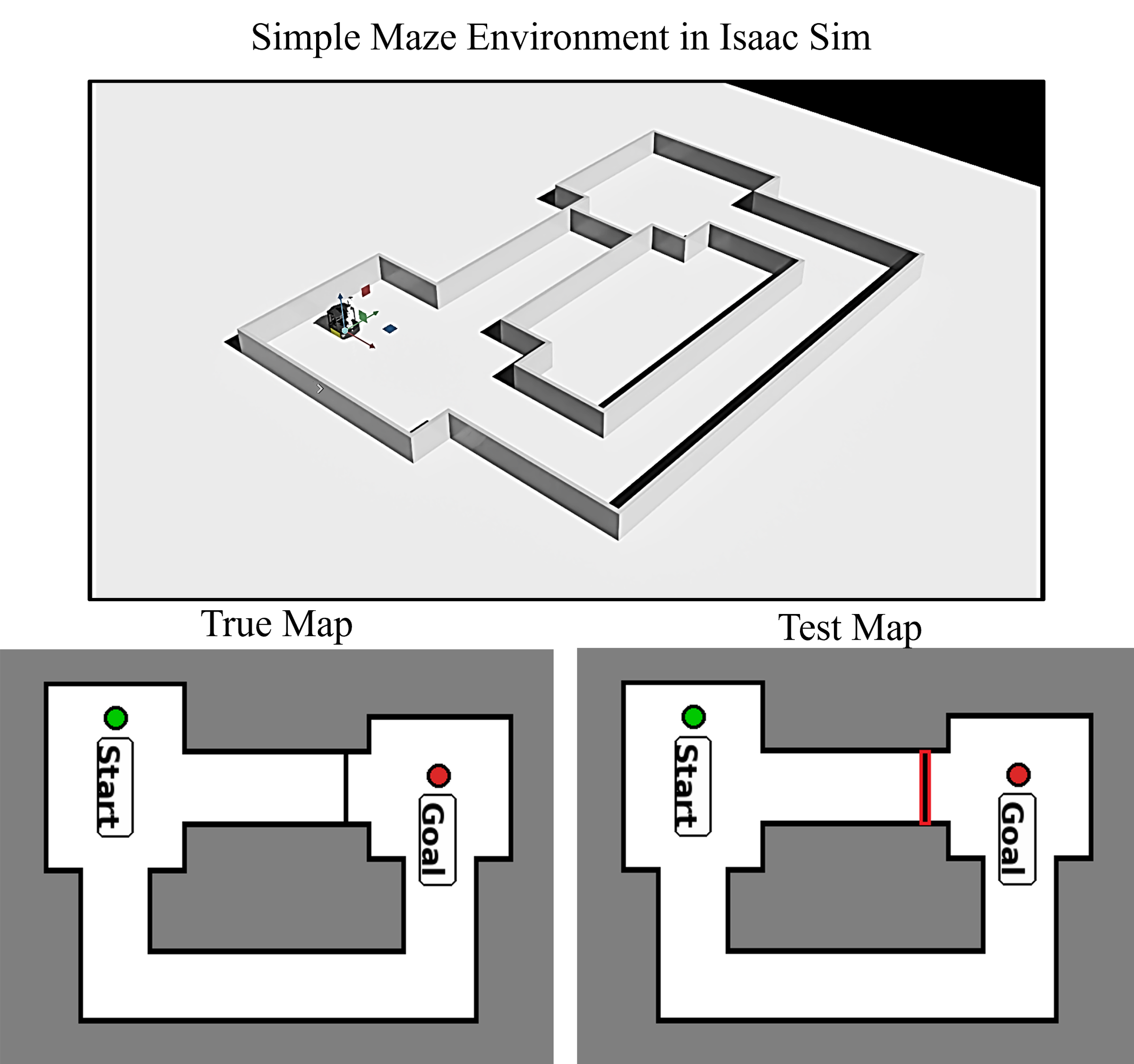}
    \caption{Simple maze environment and occupancy maps, showing the Isaac Sim scene, complete true map with the hidden wall, and incomplete test map where the direct route appears traversable.}
    \label{fig:simple_maze_environment_maps}
    \vspace{-0.25cm}
\end{figure}

\begin{figure}[t]
    \centering
    \vspace{-0.25cm}
    \includegraphics[width=0.75\linewidth]{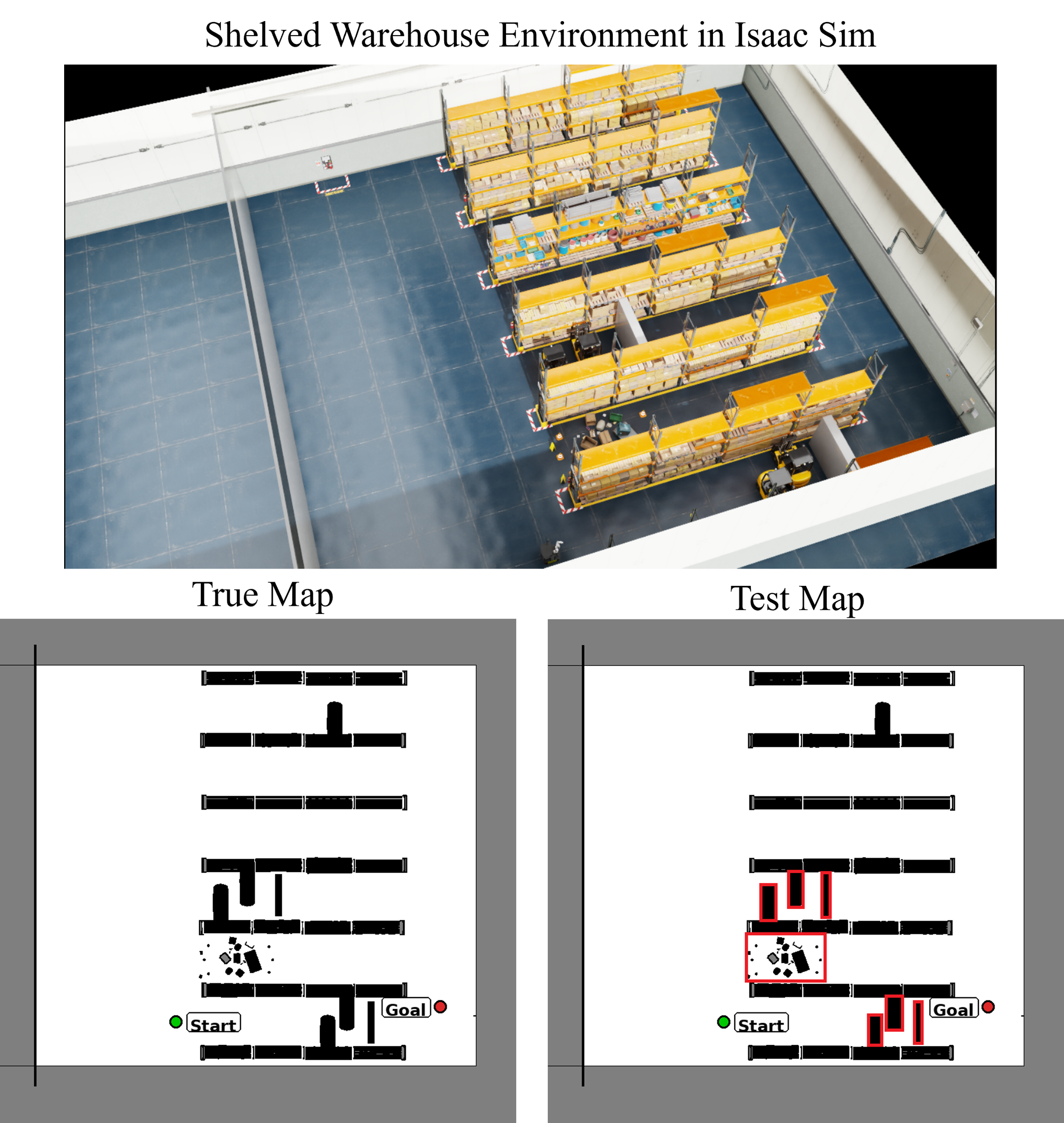}
    \caption{Shelved warehouse environment and occupancy maps, showing the Isaac Sim scene, complete true map, and incomplete test map with selected obstacles omitted and highlighted.}
    \label{fig:warehouse_environment_maps}
    \vspace{-0.25cm}
\end{figure}

The office environment, shown in Fig.~\ref{fig:office_environment_maps}, omitted three couch obstacles from the test map, including one that obstructed the apparent lobby-to-hallway route. The maze environment, shown in Fig.~\ref{fig:simple_maze_environment_maps}, omitted a wall so that the test map suggested a short direct route that was blocked in the true environment, while a longer outer route remained feasible. The warehouse environment, shown in Fig.~\ref{fig:warehouse_environment_maps}, omitted several obstacles so that multiple lower aisles appeared traversable even though they were obstructed by forklifts, wall intrusions, and scattered objects; the upper aisles remained the primary feasible alternatives.

Before runtime testing, Nav2 generated an oracle reference path using the true map for each environment; this path was not executed and was used only for trajectory overlays and deviation analysis. Each method was then evaluated on the incomplete test map using five repeated runs with identical start and goal locations. The Nav2 baseline received one final \texttt{NavigateToPose} goal at trial start, whereas the VLM-guided methods generated intermediate subgoals or waypoint queues that were grounded and executed through Nav2.

Each trial continued until goal completion, collision, or timeout due to sustained lack of progress. Success required reaching the assigned final goal without collision, timeout, or execution failure; for VLM-guided methods, the planning loop also had to ratify final goal completion. A timeout was assigned after approximately two minutes of oscillatory, stalled, or indecisive behavior without meaningful translational progress, although trials continued when the robot was still progressing or actively recovering.

Performance was evaluated using success rate, time to goal or termination, executed path length, and deviation from the oracle path. Path length was computed from consecutive logged map-frame robot positions and interpreted primarily for successful runs. Mean and maximum oracle deviation were computed as the shortest Euclidean distance from each logged robot position to the nearest oracle-path segment. Qualitative notes were also retained to interpret blocked-route recognition, repeated failed attempts, planner indecision, and local--global coordination failures.

\section{Results and Discussion}
\label{sec:results_discussion}

\begin{table*}[t]
\centering
\footnotesize
\setlength{\tabcolsep}{4pt}
\caption{Summary of navigation performance across all environments and methods. Values are medians with ranges in brackets where applicable. Path length is reported for successful runs only, while oracle-deviation metrics are reported across all runs.}
\label{tab:overall_results}
\begin{tabular}{llcccccc}
\hline
\textbf{Environment} & \textbf{Method} & \textbf{Success} & \textbf{Timeouts} & \textbf{Collisions} & \textbf{$T_{\text{goal}}$} & \textbf{Path Length} & \textbf{Mean / Max Dev.} \\
\hline
Office & Nav2 & 5/5 (100\%) & 0 & 0 
& 8:02.8 [7:54.9--8:36.6] 
& 62.98 m [62.66--64.27] 
& 2.22 / 10.62 m \\
Office & Double-VLM & 2/5 (40\%) & 3 & 0 
& 23:13.3 [18:52.3--27:34.2] 
& 98.63 m [79.14--118.13] 
& 5.77 / 11.50 m \\
Office & Single-Global VLM & 3/5 (60\%) & 2 & 0 
& 16:30.4 [12:44.9--20:38.3] 
& 82.93 m [73.26--83.30] 
& 2.48 / 10.64 m \\
\hline
Maze & Nav2 & 1/5 (20\%) & 3 & 1 
& 8:54.7 (n=1)
& 43.41 m (n=1)
& 4.25 / 5.36 m \\
Maze & Double-VLM & 2/5 (40\%) & 3 & 0 
& 17:33.8 [15:27.4--19:40.1] 
& 55.28 m [48.45--62.10] 
& 1.33 / 2.85 m \\
Maze & Single-Global VLM & 5/5 (100\%) & 0 & 0 
& 5:01.6 [4:25.4--7:54.3] 
& 39.45 m [35.27--54.06] 
& 0.56 / 1.90 m \\
\hline
Warehouse & Nav2 & 0/5 (0\%) & 5 & 0 
& -- 
& -- 
& 7.96 / 10.39 m \\
Warehouse & Double-VLM & 1/5 (20\%) & 4 & 0 
& 46:18.3 (n=1)
& 272.26 m (n=1)
& 9.40 / 17.79 m \\
Warehouse & Single-Global VLM & 0/5 (0\%) & 5 & 0 
& -- 
& -- 
& 6.46 / 10.42 m \\
\hline
\end{tabular}
\vspace{-0.4cm}
\end{table*}

\begin{figure*}[t]
    \centering
    \includegraphics[width=0.73\textwidth]{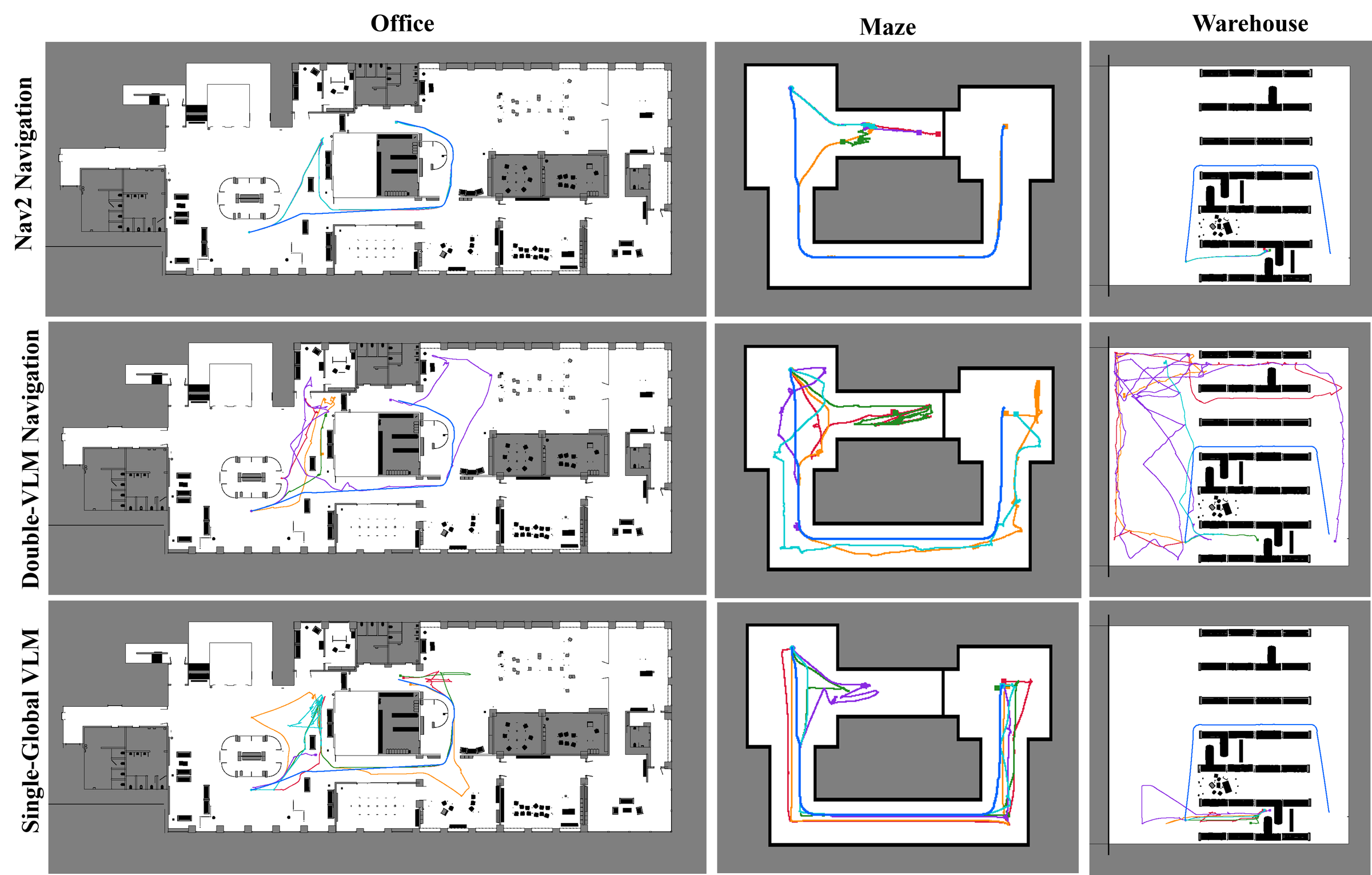}
    \caption{Combined trajectory overlays across all environments and methods. Columns correspond to the office, simple maze, and shelved warehouse environments, respectively, and rows correspond to the Nav2 baseline, Double-VLM planner, and Single-Global VLM planner. In each panel, the oracle path is shown in blue and the five repeated trial trajectories are overlaid on the corresponding true map.}
    \label{fig:combined_results}
    \vspace{-0.4cm}
\end{figure*}

Table~\ref{tab:overall_results} summarizes the quantitative results, and Fig.~\ref{fig:combined_results} shows the corresponding trajectory overlays on the true maps. Although all trials were executed using incomplete test maps, overlaying trajectories on the true maps helps interpret failures, detours, and oracle-path deviations. Overall, performance depended strongly on where the map discrepancy affected execution. When the hidden obstruction was detected in open space, as in the office environment, costmap-based replanning was sufficient. When the map error caused the robot to commit to a constrained corridor or aisle, as in the maze and warehouse, geometric replanning alone was less reliable.

In the office environment, Nav2 achieved the best performance, completing all five trials with the shortest successful paths and lowest mean oracle deviation. This indicates that the hidden couch obstruction was detected early enough for costmap updates and geometric replanning to recover. The Double-VLM and Single-Global VLM planners completed two and three trials, respectively, but their semantic recognition of the blocked route did not always produce stable executable alternatives. As shown in the office column of Fig.~\ref{fig:combined_results}, failures were mainly associated with stale local targets, poor local region choices, persistence on the blocked route, or inability to generate a reliable replacement plan. Thus, VLM guidance was not beneficial when the geometric stack already had sufficient space and sensing information to recover.

The maze environment showed the clearest benefit of VLM-guided route reinterpretation. The incomplete map suggested a short direct route, but the true environment blocked it with a hidden wall. Nav2 completed only one trial and typically failed after committing to the blocked corridor. The Double-VLM planner improved to two successes but remained limited by local subgoal selection near corners and narrow passages. In contrast, the Single-Global VLM planner completed all five trials, with the shortest median path length and lowest oracle deviation. As shown in the maze column of Fig.~\ref{fig:combined_results}, it either selected the valid outer route early or revised its waypoint plan after identifying the blocked shortcut. This result supports using VLMs as high-level route-reinterpretation modules when navigation requires abandoning an invalid route family.

The warehouse environment was the most difficult case because several lower aisles appeared traversable in the test map but were obstructed in the true scene. Nav2 completed no trials and repeatedly committed to the direct blocked aisle. The Double-VLM planner produced the only successful warehouse run, but the path was long and inefficient. The Single-Global VLM planner also completed no trials, despite having the lowest mean oracle deviation among the failed methods, showing that proximity to the oracle route alone did not ensure completion. As shown in the warehouse column of Fig.~\ref{fig:combined_results}, the Single-Global planner sometimes generated plausible upper-aisle alternatives but failed to maintain long-horizon commitment and reverted toward blocked lower aisles.

These results clarify the role of VLMs in hybrid navigation. The Double-VLM planner often identified blocked routes and produced reasonable macro-level guidance, but its local VLM struggled to convert that guidance into feasible short-horizon targets near corners, corridor edges, and aisle entrances. The Single-Global planner avoided this local VLM bottleneck and performed strongly in the maze, but its warehouse failures show that simpler architecture does not guarantee stable behavior when multiple route families remain plausible. Therefore, the results do not show that VLM-guided navigation universally outperforms Nav2. Instead, they indicate that VLMs are most useful for high-level route assessment, blocked-route identification, and corridor-level alternative selection, while successful execution still depends on deterministic grounding, costmap consistency, waypoint feasibility, local controller behavior, and route-commitment stability.

Several limitations remain. The evaluation used simulation with three environments and five repeated trials per method--environment pair, so the results should be interpreted as controlled comparative evidence rather than statistically definitive performance estimates. The observed behavior may also depend on the prompts, overlay design, decision frequency, API-based VLM responses, and deterministic conversion modules. Future work should evaluate the approach on physical robots under real sensor noise, dynamic human activity, and imperfect localization, while improving local subgoal feasibility for the Double-VLM architecture and route-commitment stability for the Single-Global architecture.

\section{Conclusion}
\label{sec:conclusion}

This study evaluated VLM-guided hybrid navigation under controlled incomplete-map conditions using paired true and test occupancy maps across three simulated indoor environments. The results show that Nav2 remains effective when hidden obstacles are detected early with sufficient recovery space, but becomes less reliable when an incomplete map commits the robot to constrained invalid routes. The VLM-guided methods improved navigation by providing high-level semantic route reinterpretation and identifying blocked or misleading paths not represented in the prior map. However, their performance remained dependent on geometric grounding, feasible subgoal or waypoint generation, and stable route commitment. Overall, the findings suggest that VLMs are best used as high-level semantic reasoning modules, while robust costmap-based planning and local execution remain essential for reliable navigation.

\bibliographystyle{IEEEtran}
\bibliography{References}

\begin{thebibliography}{10}
\providecommand{\url}[1]{#1}
\csname url@samestyle\endcsname
\providecommand{\newblock}{\relax}
\providecommand{\bibinfo}[2]{#2}
\providecommand{\BIBentrySTDinterwordspacing}{\spaceskip=0pt\relax}
\providecommand{\BIBentryALTinterwordstretchfactor}{4}
\providecommand{\BIBentryALTinterwordspacing}{\spaceskip=\fontdimen2\font plus
\BIBentryALTinterwordstretchfactor\fontdimen3\font minus
  \fontdimen4\font\relax}
\providecommand{\BIBforeignlanguage}[2]{{%
\expandafter\ifx\csname l@#1\endcsname\relax
\typeout{** WARNING: IEEEtran.bst: No hyphenation pattern has been}%
\typeout{** loaded for the language `#1'. Using the pattern for}%
\typeout{** the default language instead.}%
\else
\language=\csname l@#1\endcsname
\fi
#2}}
\providecommand{\BIBdecl}{\relax}
\BIBdecl

\bibitem{HRI-Nav}
\BIBentryALTinterwordspacing
A.~Haskard and D.~Herath, ``Secure robotics: Navigating challenges at the nexus
  of safety, trust, and cybersecurity in cyber-physical systems,'' \emph{ACM
  Comput. Surv.}, vol.~57, no.~9, Apr. 2025. [Online]. Available:
  \url{https://doi.org/10.1145/3723050}
\BIBentrySTDinterwordspacing

\bibitem{nav2docs}
S.~Macenski, F.~Mart{\'\i}n, R.~White, and J.~Gin{\'e}s~Clavero, ``{Nav2}
  documentation,'' \url{https://docs.nav2.org/}, accessed: 2026-05-05.

\bibitem{MacenkiSurvey}
\BIBentryALTinterwordspacing
S.~Macenski, T.~Moore, D.~V. Lu, A.~Merzlyakov, and M.~Ferguson, ``From the
  desks of {ROS} maintainers: A survey of modern \& capable mobile robotics
  algorithms in the robot operating system 2,'' \emph{Robotics and Autonomous
  Systems}, vol. 168, p. 104493, 2023. [Online]. Available:
  \url{https://www.sciencedirect.com/science/article/pii/S092188902300132X}
\BIBentrySTDinterwordspacing

\bibitem{MacenskiCostaware}
S.~Macenski, M.~Booker, J.~Wallace, and T.~Fischer, ``Cost-aware kinematically
  feasible planning for mobile and surface robotics,'' \emph{IEEE Robotics and
  Automation Practice}, vol.~1, pp. 81--85, 2026.

\bibitem{ICRA2023Lense}
\BIBentryALTinterwordspacing
X.~Xiao, Z.~Xu, G.~Warnell, P.~Stone, F.~G. Guinjoan, R.~T. Rodrigues,
  H.~Bruyninckx, H.~Mandala, G.~Christmann, J.~L. Blanco-Claraco, and S.~S.
  Rai, ``Autonomous ground navigation in highly constrained spaces: Lessons
  learned from the 2nd {BARN} challenge at {ICRA} 2023,'' 2023. [Online].
  Available: \url{https://arxiv.org/abs/2308.03205}
\BIBentrySTDinterwordspacing

\bibitem{VLmaps4Nav}
C.~Huang, O.~Mees, A.~Zeng, and W.~Burgard, ``Visual language maps for robot
  navigation,'' in \emph{2023 IEEE International Conference on Robotics and
  Automation (ICRA)}, 2023, pp. 10\,608--10\,615.

\bibitem{LM-Nav}
\BIBentryALTinterwordspacing
D.~Shah, B.~Osi\'nski, B.~Ichter, and S.~Levine, ``{LM-Nav}: Robotic navigation
  with large pre-trained models of language, vision, and action,'' in
  \emph{Proceedings of The 6th Conference on Robot Learning}, ser. Proceedings
  of Machine Learning Research, K.~Liu, D.~Kulic, and J.~Ichnowski, Eds., vol.
  205.\hskip 1em plus 0.5em minus 0.4em\relax PMLR, 14--18 Dec 2023, pp.
  492--504. [Online]. Available:
  \url{https://proceedings.mlr.press/v205/shah23b.html}
\BIBentrySTDinterwordspacing

\bibitem{ShahSemanticGuess}
\BIBentryALTinterwordspacing
D.~Shah, M.~R. Equi, B.~Osi\'{n}ski, F.~Xia, B.~Ichter, and S.~Levine,
  ``Navigation with large language models: Semantic guesswork as a heuristic
  for planning,'' in \emph{Proceedings of The 7th Conference on Robot
  Learning}, ser. Proceedings of Machine Learning Research, J.~Tan,
  M.~Toussaint, and K.~Darvish, Eds., vol. 229.\hskip 1em plus 0.5em minus
  0.4em\relax PMLR, 06--09 Nov 2023, pp. 2683--2699. [Online]. Available:
  \url{https://proceedings.mlr.press/v229/shah23c.html}
\BIBentrySTDinterwordspacing

\bibitem{RT-2}
\BIBentryALTinterwordspacing
B.~Zitkovich, T.~Yu, S.~Xu, P.~Xu, T.~Xiao, F.~Xia, J.~Wu \emph{et~al.},
  ``{RT-2}: Vision-language-action models transfer web knowledge to robotic
  control,'' in \emph{Proceedings of The 7th Conference on Robot Learning},
  ser. Proceedings of Machine Learning Research, J.~Tan, M.~Toussaint, and
  K.~Darvish, Eds., vol. 229.\hskip 1em plus 0.5em minus 0.4em\relax PMLR,
  06--09 Nov 2023, pp. 2165--2183. [Online]. Available:
  \url{https://proceedings.mlr.press/v229/zitkovich23a.html}
\BIBentrySTDinterwordspacing

\bibitem{NaVid}
\BIBentryALTinterwordspacing
J.~Zhang, K.~Wang, R.~Xu, G.~Zhou, Y.~Hong, X.~Fang, Q.~Wu, Z.~Zhang, and
  H.~Wang, ``{NaVid}: Video-based {VLM} plans the next step for
  vision-and-language navigation,'' 2024. [Online]. Available:
  \url{https://arxiv.org/abs/2402.15852}
\BIBentrySTDinterwordspacing

\end{thebibliography}

\end{document}